\documentclass[conference]{IEEEtran}
\IEEEoverridecommandlockouts

\usepackage{cite}
\usepackage{amsmath,amssymb,amsfonts}
\usepackage{algorithmic}
\usepackage{graphicx}
\usepackage{textcomp}
\usepackage{xcolor}
\usepackage[hidelinks]{hyperref}

\usepackage[T1]{fontenc}
\usepackage{cite,graphicx,xcolor,booktabs,tikz}
\usetikzlibrary{arrows.meta,positioning}

\def\BibTeX{{\rm B\kern-.05em{\sc i\kern-.025em b}\kern-.08em
    T\kern-.1667em\lower.7ex\hbox{E}\kern-.125em X}}

\newcommand{\runin}[1]{\textbf{#1}}

\begin{document}

\title{IMA-XR: A Modular Architecture for Lifelong-Learning Motion Agents in XR}

\author{
\IEEEauthorblockN{Bertram Taetz, Janki Dodiya, Armin Grasnick, Gabriele Bleser-Taetz}
\IEEEauthorblockA{
IT \& Engineering Department, IU International University of Applied Sciences, Erfurt, Germany\\
\{bertram.taetz, janki.dodiya, armin.grasnick, gabriele.bleser-taetz\}@iu.org
}
}\maketitle

\begin{abstract}
Virtual agents in Extended Reality (XR) increasingly need to interpret human movement, respond to language and scene context, and produce embodied actions under real-time and computational constraints. This paper presents IMA-XR, a conceptual architecture and research agenda for interactive motion agents based on Small Foundation Models (SFMs) and continual personalization. Building on an initial XR motion-agent architecture and offline prototype, IMA-XR generalizes the system perspective by integrating multimodal capture, scene-aware reasoning, motion-language processing, hybrid modular memory, and embodied execution in a closed interaction loop. It outlines a continual-learning design that combines retrieval-based in-context adaptation with parameter-efficient in-weight learning, and discusses proactive clarification and contact-aware physical interaction as architectural capabilities. Four application scenarios, sign-language assistance, humanoid robotics and assembly, industrial ergonomics, and healthcare, illustrate the intended scope. Finally, the paper proposes evaluation dimensions for motion-language quality, scene and contact consistency, real-time performance, continual adaptation, and user-centered effectiveness. The contribution is architectural and conceptual: a complete implementation and empirical validation of the integrated framework remain future work.
\end{abstract}


\section{Introduction}
Extended Reality (XR) increasingly places virtual agents in environments where they must perceive user activity, interpret instructions in context, and produce actions that remain coherent with the surrounding scene. In training, education, rehabilitation, and collaborative work, an agent may need not only to communicate but also to observe movement, explain what it perceives, demonstrate a suitable action, and adapt its behavior to a particular user or task. Such capabilities require a coordinated treatment of motion understanding, interaction, and personalization rather than a conversational interface attached to a fixed animation library \cite{slater_place_2009,kilteni_sense_2012,slater_immersion_2018,yang_embodied_2025}.

Recent work has begun to connect multimodal motion capture, reasoning-enabled motion-language models, XR applications, and embodied output within a common system concept. Yet a deployable motion agent must also handle changing scene context, ambiguous instructions, user-specific experience, and physical interaction while respecting the latency and compute limits of XR platforms. Large, general-purpose models may provide broad language capabilities, but their size and operating assumptions can be poorly matched to persistent, latency-sensitive agent instances on standalone or edge devices \cite{zeng2025xr,tang_llm_2025}.

We therefore consider XR agents as evolving embodied systems rather than static conversational models. The central design question is how a compact motion-language model can be connected to perception, scene representation, memory, action generation, and execution so that new skills and experiences can be incorporated over time without undermining previously acquired capabilities. IMA-XR addresses this question at the architectural level. It does not claim a completed end-to-end implementation; instead, it specifies the components, interfaces, use-case requirements, and evaluation dimensions needed to investigate such systems.

\runin{Contributions.} This paper presents IMA-XR as a generalized architecture and research framework for interactive motion agents in XR. Its contributions are:
\begin{itemize}
    \item \textit{Generalized agent architecture:} an extended modular architecture integrating multimodal capture, motion-language reasoning, scene awareness, continual adaptation, and physically grounded interaction.
    \item \textit{Architectural integration:} a conceptual account of the relationships and interfaces between perception, scene context, reasoning, motion generation, hybrid memory, and embodied execution in a closed interaction loop.
    \item \textit{Cross-domain use cases:} representative XR scenarios across sign-language assistance, humanoid robotics and assembly, industrial ergonomics, and healthcare, used to derive transferable functional and non-functional requirements.
    \item \textit{Evaluation framework:} a multidimensional set of proposed criteria covering motion-language capabilities, scene and contact consistency, continual adaptation, real-time system performance, and user-centered effectiveness.
\end{itemize}

\runin{Relationship to previous work and scope.} In \cite{bleser_towards_aixvr_2027}, we proposed  an initial modular target architecture connecting multimodal capture, an XR application with a reasoning-enabled motion-language AI core, and embodied output. We also described a demonstration-based personalization workflow and reported an initial offline integration of a pretrained Motion-Agent model in Unity, a six-exercise Pilates dataset~\cite{bleser_taetz_2026_25018700}, and exploratory reconstruction and physics-based execution studies; the humanoid execution tests used recorded demonstrations rather than motions generated from newly learned skills \cite{bleser_towards_aixvr_2027}. While \cite{bleser_towards_aixvr_2027} already presents the initial system architecture, IMA-XR develops that initial system concept into a broader architectural framework. It makes the XR application layer and AI core responsibilities more explicit, introduces structured scene-context enrichment and proactive clarification as parts of the interaction loop, and elaborates a hybrid modular-memory design that combines episodic retrieval with parameter-efficient skill experts and slower consolidation. It further relates these components to contact-aware and physically grounded interaction, and broadens the application perspective beyond the initial exercise-training scenario through cross-domain use cases and a systematic evaluation agenda. The continual motion-language learning mechanisms are informed by the separate work on LoRA-based motion-language experts and routing \cite{taetz_towards_2026}. The modular-memory perspective is grounded in the broader framework of \cite{dorovatas_position_2026}.

The scope of IMA-XR is architectural and conceptual. It does not report a complete implementation or experimental validation of the integrated architecture, nor does it address the motion-reconstruction fidelity limitation identified in~\cite{bleser_towards_aixvr_2027}. That limitation, the completion of the demonstration-to-deployment learning loop, and the execution of motions generated by newly learned skills are reserved for subsequent experimental work. In IMA-XR, scene grounding, contact-aware interaction, proactive clarification, and modular memory are treated as architectural directions and research opportunities, not as capabilities already validated in an end-to-end system.

\section{Literature Review / State-of-the-Art}
\label{sec:sota}

\subsection{Multimodal capturing, body representation, and motion-language data}
\label{sec:sota-capture}
Human motion capture infrastructure ranges from multi-camera marker-based \cite{colyer_review_2018} and markerless motion capture \cite{nagorny_comprehensive_2026}, over more lightweight (e.g.\ monocular) markerless \cite{goel_humans_2023} and wearable inertial measurement unit (IMU)-based \cite{caserman_survey_2020}, \cite{filippeschi_survey_2017}, \cite{marcard_sparse_2017} motion capture to sparse XR-oriented systems, the latter working with low latency based on head-mounted displays (HMDs), controllers, and / or a small number of wearable sensors \cite{dai_hmd-poser_2024}.

Human motion is commonly reconstructed and represented either as skeletal joint trajectories \cite{han_space-time_2017} or with parametric body models with a mesh surface \cite{moeslund_survey_2006}, utilizing e.g.\ the SMPL family, including SMPL \cite{loper_smpl_2015}, SMPL-H \cite{romero_embodied_2017}, and SMPL-X \cite{pavlakos_expressive_2019} or more recently the SOMA-X \cite{saito_soma_2026} model that maps to several parametric body models. These models can support full-body, hand, and facial articulation across capture, learning, and rendering pipelines.

Wearable sensing, including egocentric vision from head-mounted devices, can provide cues for estimating body motion, while scene-constrained human motion modeling helps infer body-environment contact and maintain physically grounded virtual interactions \cite{miezal_real-time_2017}, \cite{hassan_resolving_2019}.

Paired motion-text datasets such as KIT Motion-Language \cite{plappert_kit_2016}, HumanML3D \cite{guo_generating_2022}, BABEL \cite{punnakkal_babel_2021} and CompMo \cite{xu_dense_2026}, along with large-scale multi-modal datasets that jointly capture full-body, hand, and facial motion with text descriptions, such as Motion-X \cite{lin_motion-x_2024}, provide broad coverage of motion-language data from an external (third-person) perspective. Datasets like \cite{ma_nymeria_2025} and \cite{zhang_egobody_2022} take an egocentric (first-person) perspective, which is also included in Motion-X++ \cite{zhang_motion-x_2025}. Collectively, these datasets are essential for achieving broad coverage of XR-relevant data with semantic annotations. However, despite their increasing scale and diversity, they only partially capture the conditions characteristic of real XR use cases-namely, sparse sensing, situated interaction, dynamically changing environments, task-specific motion, and real-time constraints.

\subsection{Motion-language modeling for embodied agents}
Motion-language models unify motion understanding (e.g., motion captioning) and motion generation (e.g., text-to-motion). Recent general-purpose motion-language models often rely on motion tokenization or continuous latent models to interface with large language models \cite{zhang_t2mgpt_2023}, \cite{wu_motionagent_2024}, \cite{zhu_motiongpt3_2025}. Whole-body expressiveness including hands and facial expressions has been addressed, e.g.\ by multi-stream or multi-index tokenization approaches \cite{liu_t2m-x_2024}. A recent survey about state-of-the-art approaches for human motion understanding and generation, including multimodal autoregressive, diffusion and transformer models, can be found in \cite{islam_multimodal_2026}.

\subsection{Scene grounding and proactive assistance}
Language models often fail to recognize when they lack situational context. SituationalLLM \cite{khan_situationalllm_2025} demonstrates that encoding structured scene information (objects, attributes, relations) into a scene graph language can elicit proactive clarification behavior and more reliable task guidance. For XR agents, this suggests a path toward scene-aware proactivity: before acting, the agent can query the environment model (and the user) to disambiguate objects and constraints.

Text-conditioned motion in 3D scenes is an active research direction \cite{cen_generating_2024}. Generating motions conditioned on 3D indoor scenes and text descriptions, showing that explicit object grounding improves quality, was shown in \cite{cen_generating_2024}. Such results motivate explicit representations of the XR environment for motion generation.

\subsection{Real-time controllable motion generation}
\label{sec:sota-realtime}
XR requires real-time response. MotionLCM proposes real-time controllable motion generation using latent consistency models with one- and few-step inference \cite{dai_motionlcm_2024}. While IMA-XR is model agnostic, it adopts the principle that the runtime stack must be able to operate at interactive frame rates.

\subsection{Physically grounded interaction: contact and reactive control}
Text-to-motion alone does not guarantee plausible interaction with objects. CATMO introduces contact-aware motion synthesis by jointly modeling motion and human-object contact labels \cite{ma_contact-aware_2024}. This is crucial for XR training tasks such as tool use and assembly. Beyond contact, XR agents must react to physical perturbations and user impulses (e.g., being pushed or colliding). PRIMAL proposes a physically reactive motor model with an efficient adaptation mechanism \cite{zhang_primal_2025}. UniPhys unifies planning and control with diffusion forcing for robust physics-based character control \cite{wu_uniphys_2025}. There are several approaches that try to overcome the sim-to-real gap for (humanoid) robots, see e.g.\ \cite{rempe_kimodo_2026}, \cite{nvidia_gr00t_2025}, and learn embodied intelligence from physical simulators \cite{long_survey_2025}.

\subsection{Small foundation models and lifelong agent learning}
A foundation model or LFM is a large machine learning model trained on broad data, generally using self-supervised learning at scale, that can be adapted to a wide range of downstream tasks \cite{bommasani_opportunities_2022}. Small foundation models (SFMs) that we consider are foundation models that can be defined analogously to small language models \cite{belcak_small_2025}, by the ability to fit onto a common consumer electronic device and perform inference with latency sufficiently low to be practical when serving the agentic request of one user. SFMs retain the defining characteristics of broad self-supervised pretraining and adaptability to diverse downstream tasks while being substantially smaller in parameter count and computational requirements than LFMs, enabling more efficient training, deployment, and inference with particular advantages for agentic systems that repeatedly perform a limited set of tasks \cite{belcak_small_2025}. For XR, this aligns with on-device constraints and the desire to deploy many agent instances. There are two main directions to adapt foundation models effectively: (1) in-context learning (ICL), which is the ability of a pretrained foundation model to perform a new task by conditioning on instructions and example demonstrations provided in the input context, without updating the model's parameters \cite{dong_survey_2024} and (2) fine tuning, or in-weight learning (IWL). Efficient in-weight learning approaches are typically based on parameter-efficient fine-tuning \cite{zhang_parameter-efficient_2025}, e.g.\ using low rank adaptation (LoRA) \cite{hu_lora_2021}.

Lifelong learning addresses the challenge of incrementally acquiring knowledge from a sequence of tasks in dynamically changing environments, enabling models to continuously adapt without retraining from scratch. Applied to neural networks this direction is typically known as continual learning (CL), with a recent survey about different approaches, given in \cite{wang_survey_cl_2024}. Recent work about parameter-efficient continual fine-tuning methods for foundation models, including small foundation models (SFMs) can be found in \cite{coleman_parameter-efficient_2025}. Beyond model adaptation alone, lifelong learning in large language model (LLM)-based agents is increasingly viewed as a system-level capability involving multiple interacting components, such as perception, memory, and action modules \cite{zheng_lifelong_2026}. A very recent architecture employs a modular memory architecture in which a pretrained core model is coupled with a working and a long-term memory, enabling the integration of ICL with IWL within a unified framework \cite{dorovatas_position_2026}. IMA-XR proposes an instantiation of this approach for motion-agents and extends this perspective to a framework operating under the computational and interaction constraints of XR environments.

\subsection{General concept}
\label{sec:concept}
In this paper, an interactive motion agent is an embodied agent, i.e.\ an agent situated in an environment that can sense and act through a body and has the following properties:
\begin{itemize}
\item observes multimodal scene contextualized user input,
\item maintains short-term and long-term context,
\item produces both language and motion actions,
\item and can be personalized and specialized through continual acquisition of new skills.
\end{itemize}
We interpret personalizable and specializable as the ability to learn new behaviors / skills after deployment in a way that is (i) parameter-efficient, (ii) bounded in compute time, and (iii) safe with respect to previously learned skills.

In the following, based on the state-of-the-art provided, we propose the general IMA-XR architecture along with descriptions of all its components (Section~\ref{sec:arch}). Then we present four concrete use cases benefiting from this architecture (Section~\ref{sec:usecases}). Finally, we propose a set of evaluation measures covering different XR-related aspects (Section~\ref{sec:eval}), and we conclude in Section~\ref{sec:conclusion}.

\section{Architecture}
\label{sec:arch}
\begin{figure*}[!t]
\centering
\begin{tikzpicture}[
  x=1cm, y=1cm, font=\rmfamily\footnotesize,
  >={Stealth[length=2.4mm]},
  colA/.style={draw=blue!50!black,   fill=blue!7},
  colB/.style={draw=green!40!black,  fill=green!6},
  colC/.style={draw=orange!65!black, fill=orange!9},
  colD/.style={draw=violet!55!black, fill=violet!7},
  rb/.style={rounded corners=6pt, line width=0.8pt},
  inner/.style={rb, rounded corners=4pt, draw=black!75, fill=white, inner sep=5pt, align=left},
  band/.style={inner, draw=green!40!black, text width=10.2cm},
  sfm/.style={inner, fill=black!10, minimum width=10.2cm, align=center},
  reg/.style={inner, dashed},
  ltm/.style={rb, rounded corners=10pt, draw=black!75, fill=black!5, line width=1pt},
  mem/.style={inner},
  flow/.style={->, line width=0.8pt},
  fb/.style={->, dashed, line width=0.8pt},
  head/.style={font=\rmfamily\normalsize\bfseries, align=center},
  itemA/.style={font=\rmfamily\small\bfseries, align=left, anchor=west},
]

\draw[rb, colA] (0,1.8) rectangle (2.8,12.6);
\node[head, text=blue!50!black] at (1.4,11.5) {A.\\Multimodal\\capturing};
\node[itemA] at (0.25,9.6) {$\bullet$\,Body /\\\hspace{0.9em}hands /\\\hspace{0.9em}face};
\node[itemA] at (0.25,8.0) {$\bullet$\,Speech to\\\hspace{0.9em}text};
\node[itemA] at (0.25,6.7) {$\bullet$\,Eye gaze};
\node[itemA] at (0.25,5.7) {$\bullet$\,Contacts};
\node[itemA] at (0.25,4.7) {$\bullet$\,\dots};
\node[inner, draw=blue!50!black, font=\rmfamily\small\bfseries, align=center,
      minimum width=2.2cm] at (1.4,2.95) {Time-\\stamped\\streams};

\draw[rb, rounded corners=18pt, colB] (3.2,1.4) rectangle (14.9,13.2);
\node[head, text=green!40!black] at (9.05,12.65) {B. XR application layer};

\node[band, anchor=north] (b1) at (9.05,12.2)
  {\textbf{Observation \& context enrichment}\\
   Scene graph / physics, contacts, constraints / task logic / egocentric and allocentric representation};

\node[band, anchor=south] (b2) at (9.05,1.7)
  {\textbf{Action execution in XR environment}\\
   Embodied agent / avatar animation / speech synthesis / object interaction / scene update};

\draw[rb, rounded corners=14pt, colC] (3.55,3.45) rectangle (14.55,10.55);
\node[head, text=orange!65!black] at (9.05,10.1) {C. AI-Core (motion agent)};

\node[sfm] (sfm) at (9.05,9.4) {\normalsize Motion-language Small Foundation Model (SFM)};

\node[inner, anchor=north west, text width=3.6cm, minimum height=2.0cm] (wm) at (4.1,8.7)
  {{\normalsize\bfseries Working memory}\\ (real-time context)\\[3pt]
   $\bullet$\,Retrieved episodic cases\\[1pt]
   $\bullet$\,Selected parametric experts};

\node[reg, anchor=north west, text width=4.6cm] (ext) at (9.15,8.7)
  {\textbf{External regime (online)}\\ $\bullet$\,ICL + retrieval for real-time acting};
\coordinate (rx) at (9.15,0);
\node[reg, anchor=south west, text width=4.6cm] (int) at (rx |- wm.south)
  {\textbf{Internal regime (sleep / offline)}\\ $\bullet$\,Replay + long-term consolidation};

\draw[ltm] (3.95,3.6) rectangle (14.15,6.05);
\node at (9.05,5.85) {\textbf{Long-term memory}};
\node[mem, anchor=north west, text width=2.9cm, minimum height=1.75cm] (pm) at (4.15,5.55)
  {\textbf{Parametric expert bank (IWL)}\\ $\bullet$\,LoRA / PEFT experts\\ $\bullet$\,Consolidated skills};
\node[mem, anchor=north, text width=1.9cm, align=center, minimum height=1.75cm] (rt) at (9.05,5.55)
  {\textbf{Autoencoder router}\\ Seen / unseen};
\node[mem, anchor=north east, text width=2.9cm, minimum height=1.75cm] (ec) at (13.95,5.55)
  {\textbf{Episodic case bank (ICL)}\\ $\bullet$\,Experience memory\\ $\bullet$\,Demonstrations};

\draw[fb] (sfm.south -| wm.north) -- (wm.north);
\coordinate (q1) at (4.8,6.05);
\coordinate (q2) at (6.0,6.05);
\coordinate (q3) at (7.2,6.05);
\draw[flow] (q1) -- (q1 |- wm.south);
\draw[flow,<->] (q2) -- (q2 |- wm.south);
\draw[flow] (q3) -- (q3 |- wm.south);
\draw[flow,<->,dashed] (pm.east) -- (rt.west);
\draw[flow,<->,dashed] (rt.east) -- (ec.west);
\draw[fb] (pm.west) -- ++(-0.4,0) |- (sfm.west);

\draw[rb, colD] (15.3,1.8) rectangle (18.1,12.6);
\node[head, text=violet!55!black] at (16.7,11.5) {D.\\Output\\devices};
\node[itemA] at (15.65,9.6) {$\bullet$\,HMD};
\node[itemA] at (15.65,8.2) {$\bullet$\,Display};
\node[itemA] at (15.65,6.8) {$\bullet$\,Audio};
\node[itemA] at (15.65,5.4) {$\bullet$\,\dots};

\draw[flow] (2.8,7.2) -- (3.2,7.2);
\draw[flow] (14.9,7.2) -- (15.3,7.2);
\draw[flow] (9.05,3.45) -- (b2.north);
\draw[flow] (b1.south) -- (9.05,10.55);

\fill[black] (9.05,0.75) circle (0.22);
\fill[black, rounded corners=3pt] (8.6,-0.1) rectangle (9.5,0.45);
\node[anchor=west] at (9.7,-0.05) {User interaction};
\node at (9.05,1.15) {Closed-loop, real-time interaction};
\draw[fb, black!60] (8.6,0.1) -- (1.4,1.8);
\draw[fb, black!60] (9.5,0.1) -- (16.7,1.8);

\draw[rb, rounded corners=5pt, draw=black!60, fill=white] (15.0,-0.5) rectangle (18.1,1.2);
\draw[flow] (15.15,0.85) -- (15.95,0.85);
\node[anchor=west, align=left] at (16.0,0.85) {Data /\\control flow};
\draw[fb] (15.15,0.05) -- (15.95,0.05);
\node[anchor=west, align=left] at (16.0,0.05) {Feedback /\\interaction};
\end{tikzpicture}
\caption{Conceptual overview of the IMA-XR architecture. The XR application layer (B) hosts the AI core (C) and provides scene-context enrichment and embodied execution. The diagram summarizes proposed components and information flows; it does not imply that all components have been implemented or evaluated as an integrated system.}
\label{fig:arch}
\end{figure*}
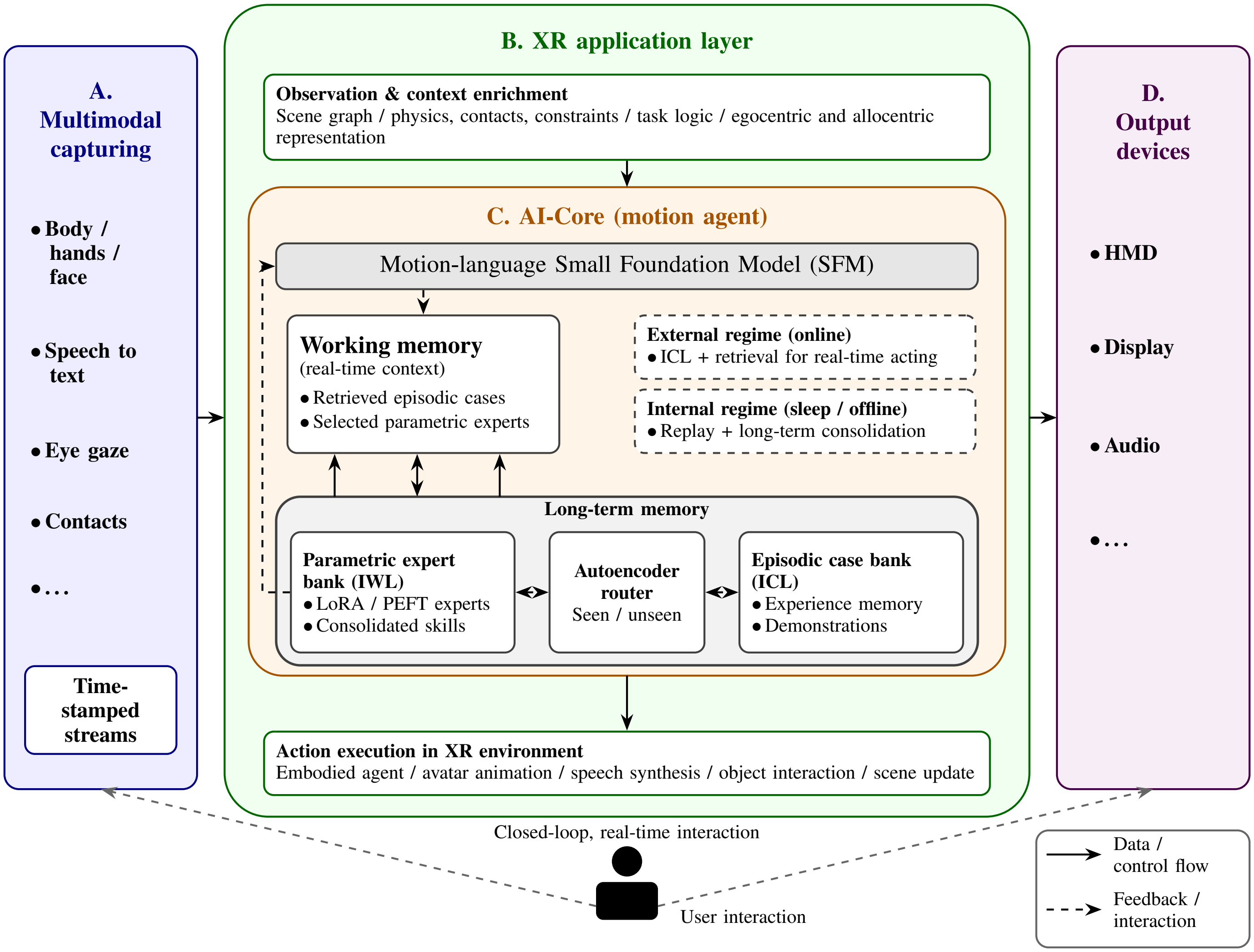

The IMA-XR architecture, as sketched in Figure~\ref{fig:arch}, is organized into four main modules: (A) Multimodal capturing, (B) XR application layer, (C) AI core (also referred to as motion agent), and (D) Output devices. The proposed architecture is designed for closed-loop, real-time interaction: multimodal capture streams user observations (e.g., body kinematics, text, and body-to-environment contacts) to the XR application layer, where they are enriched with scene context and passed to the AI core. The AI core is centered on a motion-language Small Foundation Model (SFM), conceptually organized according to the modular-memory framework of \cite{dorovatas_position_2026}, which separates a stable core model from a transient working memory and an experience-accumulating long-term memory (LTM). In IMA-XR, this LTM is itself two-tiered, combining a parametric expert bank with a non-parametric episodic case bank (Section~\ref{sec:hybrid}), so that the system jointly supports rapid ICL for novel situations and stable IWL for consolidated skills \cite{taetz_towards_2026}, \cite{dorovatas_position_2026}. As in \cite{dorovatas_position_2026}, the system alternates between an external interaction regime, in which the agent conditions on working memory to act in real time, and an internal consolidation regime (sleep phase), in which accumulated experience is periodically distilled into the parametric memory. Based on the streamed information, the AI core produces motion and language actions; the XR application executes these actions within a simulated (or mixed) environment, mainly via an embodied agent, returning updated scene state and scene representation. At deployment, the design targets latency-critical inference on an edge device (e.g., HMD-class hardware or a local workstation), while parameter-efficient skill learning and consolidation may be performed during offline or low-activity periods and subsequently integrated as updated expert adapters. The placement and timing of these operations are design choices that require validation for each deployment.

\subsection{Multimodal capturing}
Multimodal capturing provides synchronized inputs (user input) for both online interactive operation and offline demonstration capture. We distinguish (i) a lightweight mode typically used during interactive XR sessions and (ii) a detailed mode typically used to record expert demonstrations, to calibrate user-specific movements, or for interactive XR sessions, which require high level-of-detail kinematics (e.g.\ detailed full-body motion in a physical training scenario). In detailed mode, delivered kinematic data may include full-body motion, articulated hands, face and gaze signals. In lightweight mode, delivered kinematic data may rely on HMD and controller tracking and optionally partial body pose estimation.

All capturing outputs are produced as time-stamped streams in a consistent coordinate system and at a defined sampling rate. The primary output is a kinematic representation that is compatible with both learning and XR rendering, such as the SMPL-family formats introduced in Section~\ref{sec:sota-capture}. Additional streams include e.g.\ transcribed language (speech-to-text), interaction events (e.g., contacts, object selection, grab, release) and physiological signals, which can be integrated in low-latency local pipelines that can be combined with quantized LLMs, similar to \cite{machacek_turning_2023}, \cite{ethiraj_toward_2025}. These synchronized streams enable the construction of aligned training tuples for skill learning and provide the online observation interface (user input) for the motion agent.

\subsection{XR application layer}
The XR application hosts the interactive environment, rendering, and task logic. It maintains the scene state (objects, constraints, and interaction logic) based on a structured scene representation, including e.g.\ object identities, poses, relations, affordances, physics, and safety constraints (e.g., grabbable, fragile, hazardous). This is used to enrich the user input with scene context and pass it on to the AI core for producing (in inference mode) situational and physically plausible behavior (generated actions). Note that the XR application layer translates between allocentric scene representation and egocentric user descriptions before passing the context to the AI core. The XR application also renders the scene, the user avatar (based on the observed user input) and the embodied agent (based on the generated actions) in a real-time engine (e.g., Unity or Unreal). Rendering the embodied agent includes e.g.\ retargeting predicted kinematics to the character rig, executing grasp controllers, and synthesizing speech (text-to-speech). This separation allows the AI core to focus on understanding, decision-making and generation while the XR layer guarantees consistent execution in the target engine.

\subsection{AI core: Motion-language SFM and CL engine}
\label{sec:aicore}
At the center of the proposed IMA-XR framework is a compact motion-language SFM intended to support bidirectional mappings between (i) motion and language and (ii) scene context and action generation. The model is used for (a) motion understanding (motion-to-text, e.g., captioning, explanation, assessment), (b) motion synthesis and control (text-/scene-to-motion), and (c) interactive expert selection (expert routing) from combined motion and language observations. To achieve high perceptual quality in XR and low latency, we use latent language and motion representations as advocated by \cite{wu_motionagent_2024}, \cite{zhu_motiongpt3_2025}, \cite{wang_motiongpt-2_2024}, \cite{wang_motionbricks_2026},\cite{geng_armflow_2025}: raw kinematics are encoded and can be used to condition the SFM and are decoded back into kinematics for the XR application.

Lifelong personalization is specified through a conceptual CL engine that instantiates the modular memory framework of \cite{dorovatas_position_2026}, coupling the frozen-at-inference core model with a working memory and a hybrid, two-tier long-term memory, as illustrated in Figure~\ref{fig:arch}. The core model is frozen during the external regime (i.e., not updated per-interaction) but is not permanently static: as in \cite{dorovatas_position_2026}, its parameters are revised at a much slower cadence during the internal regime, distinguishing this from a literally frozen backbone.

The following subsections describe the autoencoder router (Section~\ref{sec:router}), the hybrid long-term memory (Section~\ref{sec:hybrid}), the operational regimes and consolidation (Section~\ref{sec:regimes}), and scene-aware proactivity and physical grounding (Section~\ref{sec:scene}).

\subsubsection{Active gating: autoencoder router}
\label{sec:router}
Incoming multimodal input (the current caption, scene-grounded instruction, or encoded motion context) is first mean-pooled into a compact embedding using the SFM's own input and hidden representations. An autoencoder router, extending the task-agnostic routing strategy of \cite{taetz_towards_2026}, \cite{ge_dynamic_2025} maps this embedding through a bottleneck and scores it via reconstruction loss against a set of per-expert thresholds, deciding whether the current input is \textit{seen} (well-represented by an existing skill) or \textit{unseen} (novel).
\begin{itemize}
\item \textit{Seen path:} the router activates the corresponding LoRA expert from the parametric memory bank (Section~\ref{sec:hybrid}, parametric memory-expert bank), and the SFM, conditioned on this adapter, produces the response or motion directly. No retrieval or extra context injection is required, keeping inference latency low and bounded.
\item \textit{Unseen path:} rather than falling back to an undifferentiated base-model response, the router triggers retrieval from the non-parametric episodic case bank (Section~\ref{sec:hybrid}, non-parametric memory-episodic case bank), populating working memory with retrieved exemplars for in-context adaptation.
\end{itemize}
This extends the task-agnostic expert-routing strategy of \cite{taetz_towards_2026}. In that work, inputs not reliably assigned to a trained expert fall back to the base adapter. IMA-XR proposes a different system-level response to such unseen inputs: the router actively triggers retrieval from the episodic case bank and injects the retrieved examples into working memory. This retrieval-and-injection pathway is a proposed architectural extension, not a capability evaluated in the cited continual-learning study.

\subsubsection{Hybrid long-term memory}
\label{sec:hybrid}
Following the modular-memory perspective of \cite{dorovatas_position_2026}, long-term memory is proposed as the locus of experience accumulation and rapid adaptation. IMA-XR proposes to instantiate this LTM as two complementary, jointly indexed components that trade off stability against plasticity:

\runin{Parametric memory-expert bank.} Each consolidated skill (e.g., a specific assembly step or physiotherapy exercise) is represented as a dedicated LoRA adapter in the expert bank (LoRA expert), consistent with the LoRA-MoE CL engine of \cite{taetz_towards_2026}. These experts support known tasks with high efficiency and without external retrieval at inference time. Learned experts are stored in a registry with metadata (e.g.\ domain, creator, validation status, safety constraints). This enables controlled deployment: skills can be frozen after validation, reverted if unsafe behavior is detected, or pruned / merged to meet memory budgets on edge devices as well as integration of established experts into the core-model.

\runin{Non-parametric memory-episodic case bank.} When the router flags an input as unseen, the system relies on a case bank that stores interaction traces as tuples $(s, a, c)$, where $s$ is the pooled state embedding of the current context (caption prompt or embedded motion context), $a$ is the demonstrated action or target sequence (motion tokens / embeddings for motion generation, or caption tokens for motion understanding), and $c$ is a scalar confidence or validation signal derived from the skill registry's existing validation pipeline (e.g., expert-reviewer approval, or a physics / contact-consistency check) rather than an externally supplied reward. At inference, the $K$ most similar cases are retrieved by cosine similarity in embedding space and injected into working memory as in-context exemplars, enabling one-shot or few-shot adaptation to the current situation without any weight update. This split lets the system separate what it already knows reliably (fast, parametric, low-latency) from what it has seen only a few times (slower, retrieval-based, sample-efficient)-directly mirroring the complementary fast / slow learning systems motivated in \cite{dorovatas_position_2026} and grounded in the broader continual-learning literature on stability-plasticity trade-offs \cite{zheng_lifelong_2026}, \cite{coleman_parameter-efficient_2025}, \cite{dorovatas_position_2026}.

\subsubsection{Operational regimes and consolidation}
\label{sec:regimes}
Consistent with the two-regime perspective of \cite{dorovatas_position_2026}, the proposed IMA-XR CL engine would alternate between:

\runin{External regime (inference).} The agent generates actions by conditioning the core model on working memory, which is populated either by the directly selected expert (seen path) or by retrieved episodic cases (unseen path). This is the regime used during interactive XR sessions and must satisfy the real-time constraints discussed in Section~\ref{sec:sota-realtime}.

\runin{Internal regime (consolidation, ``sleep phase'').} During inactive periods (e.g., between XR sessions or scheduled maintenance windows), the proposed system would replay clustered episodic cases from the case bank and consolidates recurring patterns into the parametric memory through expert birth: a new LoRA adapter is trained (or an existing related adapter is updated), optionally combined with orthogonal partitioning or regularization, to minimize interference with previously consolidated skills, following the isolation-then-merge strategy already used for skill adapters in Section~\ref{sec:hybrid} (``LoRA experts''), which can be extended with hierarchical compression techniques of \cite{coleman_ham_2025}, \cite{qian_treelora_2026}. After expert birth or update, the autoencoder router is extended with a new entry (retrained or fine-tuned on the updated population) so that future occurrences of the consolidated pattern are routed to the seen path rather than triggering retrieval.

\runin{Slow-frequency core consolidation.} In this design, expert birth would operate the LoRA bank at a comparatively fast cadence (whenever sufficient episodic evidence accumulates for a pattern), the SFM's own backbone parameters are updated only on a much slower timescale, distilling broadly useful capabilities from the expert bank into the base model, consistent with the periodic base-SFM updates already described in Section~\ref{sec:aicore} and with the low-frequency in-weight consolidation step of \cite{dorovatas_position_2026}. This reduces the overhead of an ever-growing adapter population and improves high-level generalization, while leaving fast skill acquisition to the expert bank and case bank described above.

\runin{Summary.} These three mechanisms, active gating, hybrid long-term memory, and dual-regime consolidation, instantiate the general modular memory framework of \cite{dorovatas_position_2026} as a concrete, motion-language CL engine, extending the LoRA-MoE routing of \cite{taetz_towards_2026} with an explicit episodic fallback and a principled consolidation pathway from retrieval-based adaptation to parametric skill acquisition.

\subsubsection{Scene-aware proactivity and physical grounding}
\label{sec:scene}
In addition to multimodal motion-language processing, IMA-XR proposes a structured scene representation (e.g., a scene graph) to ground the agent in the current XR environment. This helps the agent interpret references to objects and locations, assess whether actions are feasible, and ask clarification questions (queries) when relevant context is missing \cite{khan_situationalllm_2025}, \cite{cen_generating_2024}. To support believable and valid interaction, IMA-XR includes contact and physical response as design requirements for execution, so that generated behavior remains plausible when interacting with objects or reacting to user-driven disturbances \cite{ma_contact-aware_2024}, \cite{zhang_primal_2025}, \cite{wu_uniphys_2025}.

\section{Use Cases}
\label{sec:usecases}
The IMA-XR framework is intended for domains in which interaction motifs repeat (enabling compact specialization) but must be adapted to a particular environment, user population, or institutional protocol. This setting is characteristic for training, rehabilitation, and industrial assistance, and aligns naturally with SFMs specialized through rapid parameter-efficient training. The following four illustrative use cases are design scenarios, not implemented or experimentally validated applications.

\subsection{Use Case A: Sign-language motion agent}
\runin{Scenario.} The agent acts as an embodied sign-language assistant in XR, translating text prompts into sign-language motion and providing motion-to-text captioning for observed signing. The XR setting may be a classroom or remote communication environment in which users interact with a virtual character at close range.

\runin{Personalization and CL.} Sign languages exhibit strong interpersonal and regional variation. IMA-XR therefore treats new signing styles as skills that can be acquired from short demonstration sets. Each newly learned variant can be integrated as an expert, enabling rapid adaptation while preserving the baseline vocabulary.

\runin{Technical requirements.} This case is particularly sensitive to high-fidelity hand articulation and temporal precision. It benefits from detailed multimodal capture for demonstrations (high-resolution finger pose) and possibly lightweight multimodal capture at runtime (controller-based hand tracking), with robustness to partial or noisy measurements.

\subsection{Use Case B: Humanoid robotics / assembly-line skill learning}
\runin{Scenario.} In a manufacturing training setting, a domain expert demonstrates a new assembly gesture or inspection procedure within an XR environment that mirrors the workstation layout. The motion agent learns the demonstrated procedure and can subsequently (i) demonstrate the motion for trainees, (ii) provide step-by-step guidance grounded in the scene graph, and (iii) optionally export the learned motion representation as a trajectory or policy for a humanoid robot, by adapting e.g.\ \cite{ze_twist_2025}, \cite{ze_twist2_2025}, \cite{luo_sonic_2025}, \cite{liao_beyondmimic_2025}.

\runin{Personalization and CL.} Assembly procedures are naturally modular and protocol-based. IMA-XR stores each new procedure as an expert and relies on task-agnostic routing to activate the correct procedure based on scene state and user input. New variations can directly be integrated via ICL during external regime and consolidated (internal regime) to obtain a new or updated expert. This enables incremental growth of a plant-specific skill library without catastrophic forgetting.

\runin{Technical requirements.} This use case emphasizes contact correctness (hands must interact with the correct parts), safety-awareness and scene grounding (the right object instance must be selected). Contact-aware synthesis \cite{ma_contact-aware_2024} and physics-reactive adaptation \cite{zhang_primal_2025}, \cite{wu_uniphys_2025} are essential to achieve realism and training validity.

\subsection{Use Case C: Industrial ergonomist / trainer}
\runin{Scenario.} The agent functions as a virtual ergonomist that observes workers' motion in an XR simulation of a workplace, detects risk patterns (e.g., excessive trunk flexion or repetitive reaching), and demonstrates safer alternatives. This scenario is well-suited for motion understanding (motion-to-text explanations) coupled with motion generation (demonstrations).

\runin{Personalization and CL.} Workplaces differ in layout, tool geometry, and local protocols. IMA-XR specializes to a site by learning workstation-specific interaction patterns (e.g., correct lifting technique for a particular assembly part) as LoRA experts. Scene-aware proactivity enables the agent to request missing context (``Which tool are you using?'') and to ground feedback in spatial relations provided by the scene graph \cite{khan_situationalllm_2025}.

\runin{Technical requirements.} Key requirements include robust motion analysis under partial tracking, explanation quality, and real-time responsiveness to enable immediate corrective feedback.

\subsection{Use Case D: Healthcare / physiotherapist}
\runin{Scenario.} The agent acts as a virtual physiotherapist that guides patients through rehabilitation exercises, provides real-time feedback, and produces longitudinal summaries for clinicians. The XR environment can be tailored to engagement and adherence (gamified tasks) while maintaining clinically meaningful execution constraints.

\runin{Personalization and CL.} Rehabilitation is inherently individualized: patients differ in gait patterns, range of motion, and compensatory strategies. IMA-XR enables few-shot adaptation to patient-specific motion signatures (e.g., hemiparetic gait) by ICL and subsequent learning of a dedicated LoRA expert from short recordings. This supports personalized demonstrations and more accurate feedback while keeping prior skills intact.

\runin{Technical requirements.} This case requires detailed kinematics capture, privacy-preserving learning (preferably local / on-device training), and evaluation metrics aligned with clinical outcomes.

\section{Evaluation Measures}
\label{sec:eval}
We propose evaluating IMA-XR along the following axes, which are all relevant to XR: (A) motion-language quality, (B) contact and physics realism, (C) real-time performance, (D) CL behavior, and (E) user experience and effectiveness.

\subsection{Motion-language quality}
Evaluation of the IMA-XR AI core must capture both directions of the motion-language interface. For motion understanding, it should be evaluated whether generated descriptions preserve the semantics of observed motion in the respective context (environment) and highlight task-relevant deviations (e.g., incorrect joint usage in rehabilitation). For motion synthesis, it should be evaluated whether generated kinematics are (i) semantically aligned with the instruction, (ii) temporally coherent, and (iii) sufficiently expressive for the target embodiment. In practice, text-motion alignment can be quantified through retrieval and embedding-based measures on paired motion-text datasets, complemented by task-specific success criteria (e.g., correctly identifying an exercise phase, expert) see also \cite{taetz_towards_2026}, \cite{guo_generating_2022}, \cite{wu_motionagent_2024}, \cite{zhu_survey_2023}. When whole-body expressiveness is required, evaluations should explicitly include hands and face, leveraging representations and benchmarks for articulated generation \cite{liu_t2m-x_2024}.

Since IMA-XR is designed for situated XR environments, the alignment between language, motion, and scene context must be assessed. We therefore recommend reporting scene-conditioned correctness: the proportion of generated motions that satisfy object- and relation-level constraints derived from the scene graph (e.g., selecting the correct target object instance), following recent work on text-conditioned motion in 3D scenes, such as \cite{cen_generating_2024}.

\subsection{Contact and physics realism}
To achieve relevant realism and validity, motion quality must be evaluated also with respect to physical interaction constraints. For object manipulation tasks, we recommend measuring contact consistency as the agreement between predicted contact states (e.g., hand-object contact labels) and contact events realized by the simulator. This can be operationalized as precision / recall over contact labels, contact timing error, and penetration / slippage statistics, following contact-aware motion synthesis approaches \cite{ma_contact-aware_2024}.

Beyond object manipulation, global physical plausibility and ground-contact fidelity should be quantified to ensure the motion is grounded and stable for XR avatars. We recommend employing the Averaged Skating Ratio (ASR) to detect foot-sliding and the Averaged Non-Collision Ratio (ANCR) to monitor ground penetration, as these provide objective bounds on the physical validity of locomotive behaviors \cite{zhang_primal_2025}.

Furthermore, even in physics-based systems where a simulator enforces hard constraints, generative models can still exhibit subtle artifacts that degrade realism. These should be measured using foot-floating metrics (the distance between the foot and the ground during expected contact) and motion jerk to evaluate the stability and naturalness of the transition between atomic actions \cite{wu_uniphys_2025}. Finally, to objectively quantify the ``jitteriness'' of a character, which often occurs when a generative policy struggles with high-dimensional control, we suggest reporting joint positional acceleration and smoothness indicators \cite{yao_moconvq_2023}, comparing the generated results against real human motion manifolds.

\subsection{Real-time performance in XR}
Real-time constraints are a first-order requirement in XR. We propose measuring end-to-end latency from user observation to executed agent behavior, decomposed into (i) sensing and synchronization, (ii) preprocessing and scene graph construction, (iii) model inference (including expert routing), and (iv) XR engine execution and rendering. Reporting this decomposition allows reproducible comparisons and highlights which component dominates the interaction loop.

In addition to latency, we recommend measuring throughput (sustained update rate for motion generation / control) and characterizing stability under extended operation (e.g., whether jitter increases over time). Finally, the memory footprint should be reported as a function of the baseline SFM size and the number of concurrently available experts. This is critical for edge deployment where multiple skills must remain accessible without exceeding device limits.

\subsection{Continual learning: stability-plasticity trade-off}
\label{sec:eval-cl}
The defining claim of IMA-XR is that an embodied agent can be specialized repeatedly after deployment while remaining reliable. This requires quantifying the stability-plasticity trade-off, i.e., learning speed for new skills (plasticity) versus preservation of previously acquired behaviors (stability), following established CL evaluation practice \cite{wang_survey_cl_2024}.

\runin{Benchmark.} We propose a sequential benchmark in which a baseline skill set $S_0$ (e.g., locomotion, general gestures, basic object interactions) is established and then extended by $k$ additional skills $S_1, \dots, S_k$ learned from few-shot demonstrations via new LoRA experts, extending the continual motion-language framework \cite{taetz_towards_2026}. After learning each $S_i$, three measures should be reported:
\begin{enumerate}
\item \textit{Retention (stability):} performance on $S_0$ and all earlier $S_{<i}$, yielding a retention curve and a backward-transfer score \cite{diaz_metrics_2018}.
\item \textit{Acquisition speed (plasticity):} training time and number of demonstrations required to reach a predefined quality threshold for $S_i$; forward transfer should be reported where possible \cite{diaz_metrics_2018}.
\item \textit{Interference:} drift in model outputs for fixed prompts / contexts that probe earlier skills (e.g., changes in generated kinematics for an unchanged instruction). For healthcare use cases, interference should be graded against a clinical scale (ideal, medically feasible, compensatory, harmful / impossible) rather than judged as binary.
\end{enumerate}

\runin{Cost and comparability.} To keep results comparable across CL strategies and relevant for on-device deployment, per-update compute and memory cost should be reported alongside these measures. Discussions on CL metrics for industrial use can be found in \cite{abbas_industrial_2023}.

\subsection{User experience and effectiveness}
Because IMA-XR shifts from static scripts to real-time lifelong adaptation, technical performance alone is insufficient to determine whether the system is usable and beneficial in practice \cite{wienrich_extended_2021}, \cite{reiners_combination_2021}, \cite{firoozi_foundation_2025}, \cite{kudithipudi_biological_2022}. This evaluation axis therefore focuses on four human-centered dimensions:

\runin{Usability and interaction burden} assesses the cognitive and functional demands placed on users as they operate, demonstrate, correct, and interact with the agent. Prior XR studies use tools such as SUS, UEQ, and NASA-TLX, with selection depending on users, evaluation goals, and technology characteristics \cite{ouedraogo_tools_2025}; recent work also adapts workload assessment to XR-specific interaction demands, such as XR-TLX \cite{vidal-balea_advancing_2024}.

\runin{XR-specific comfort, presence, and embodiment} evaluates whether interaction with the embodied agent remains comfortable, spatially coherent, and physically believable within the immersive scene. This is important because perceptible latency, visual stutter, cybersickness, weak spatial grounding, or poor body-motion correspondence can reduce comfort, task performance, and the user's ability to interpret or follow the agent. Relevant instruments include SSQ, VRSQ, or CSQ-VR for cybersickness, IPQ for spatial presence, and VEQ for embodiment and agency, with selection depending on whether the study emphasizes comfort, scene co-location, or body ownership \cite{kourtesis_cybersickness_2023}, \cite{stauffert_latency_2020}, \cite{schubert_experience_2001}, \cite{slater_separate_2022}, \cite{roth_construction_2020}.

\runin{Trust, safety, and social interaction} should be evaluated because IMA-XR agents are adaptive and may act as coaches, collaborators, or guides. Users must be able to interpret the agent's behavior, calibrate trust appropriately, and feel that interaction remains safe and socially responsive as new skills emerge. Relevant instruments include the Networked Minds Social Presence Inventory and established trust-in-automation scales \cite{biocca_toward_2003}, \cite{kyrlitsias_social_2022}, \cite{jian_foundations_2000}, \cite{lee_trust_2004}.

\runin{Application-specific effectiveness} complements subjective UX with objective domain-specific metrics, such as temporal accuracy, kinematic alignment, motion clarity, range of motion, error rates, or sign recognizability. Depending on the domain, standardized tools such as RULA \cite{mcatamney_rula_1993} or REBA \cite{hignett_rapid_2000} can be used for ergonomics and body guidance, while Fugl-Meyer \cite{fugl-meyer_post-stroke_1975} can be used for rehabilitation and physiotherapy.

\runin{Longitudinal assessment} Because IMA-XR relies on lifelong personalization, evaluation should be longitudinal. In addition to measuring initial usability, tracking both UX measures and objective task metrics across sessions can capture changes in user experience and task performance over time, while also determining whether personalization reduces workload, improves trust calibration, and preserves safety and comfort as the agent adapts.

\section{Discussion and Conclusion}
\label{sec:conclusion}
This paper argues that XR motivates a class of virtual agents that are not only conversational, but also embodied, interactive, and adaptive. To this end, we presented IMA-XR as a conceptual modular framework that combines motion-language modeling, scene-aware reasoning, and physically grounded action generation within a closed interactive loop and CL.

Our central claim is that static, one-size-fits-all models are poorly matched to XR, where users, tasks, and environments vary across deployments and evolve over time. We therefore advocate small foundation models that can be specialized after deployment through parameter-efficient CL from demonstrations. In this view, an XR motion agent is not a fixed model, but an evolving system that can acquire new skills while remaining compatible with practical latency and compute constraints.

IMA-XR is intended as a unifying perspective across several research directions that are often treated separately. Motion-language models provide the basis for understanding and generating behavior; scene grounding supports situational awareness and proactive assistance; and contact-aware and reactive control help ensure that generated actions remain plausible under interaction and environmental constraints. The presented use cases, sign language, humanoid robotics / industrial assembly, ergonomics, and healthcare / physiotherapy, illustrate that this need is not domain-specific but arises whenever embodied assistance must be adapted to particular users, tasks, and settings.

Several challenges remain open. Demonstration capture must balance sensing fidelity against deployability. Expert routing must remain reliable under ambiguous context, particularly in safety-critical scenarios. Continual adaptation also raises privacy and governance requirements, including support for on-device learning and auditable skill updates. Finally, evaluation standards for XR-specific continual motion-language agents are still emerging. This motivates the multidimensional evaluation perspective proposed in this paper, spanning motion-language quality, physical plausibility, real-time performance, continual adaptation, and user-centered effectiveness.

IMA-XR should be understood not as a validated technical recipe but as a research agenda for interactive motion agents in XR. Its main contribution is to frame personalization, embodiment, and lifelong adaptation as first-class design requirements, and to outline an architectural direction that connects XR, motion-language modeling, embodied AI, and CL.

\section*{Acknowledgment}
This work was funded by the IU International University of Applied Sciences via the Research Incubator IMA-XR.

\bibliographystyle{IEEEtran}
\bibliography{ima_xr_cleaned}

\end{document}